\documentclass[10pt,conference]{IEEEtran}
\usepackage[letterpaper,top=0.75in,bottom=1in,left=0.625in,right=0.625in,columnsep=0.25in]{geometry}
\usepackage[utf8]{inputenc}
\usepackage[T1]{fontenc}
\usepackage{amsmath,amssymb}
\usepackage{graphicx}
\usepackage{booktabs}
\usepackage{multirow}
\usepackage{xcolor}
\usepackage{url}
\usepackage[hidelinks]{hyperref}
\usepackage{cleveref}
\usepackage{xspace}
\newcommand{\ie}{\textit{i.e.,}\@\xspace}
\newcommand{\eg}{\textit{e.g.,}\@\xspace}
\usepackage{subcaption}
\usepackage{dsfont}
\usepackage{todonotes}

\usepackage{tikz}                                   %
\usetikzlibrary{positioning,fit,arrows.meta,calc}   %
\usepackage{pgfplots}\pgfplotsset{compat=1.18}      %
\usepgfplotslibrary{groupplots}                     %
\usepackage{pgfplotstable}                          %
\usepackage{cite}
\definecolor{mA}{HTML}{1F77B4}\definecolor{mB}{HTML}{D62728}
\definecolor{mC}{HTML}{2CA02C}\definecolor{mD}{HTML}{9467BD}
\definecolor{mE}{HTML}{FF7F0E}\definecolor{mF}{HTML}{8C564B}
\definecolor{mG}{HTML}{E377C2}\definecolor{mH}{HTML}{17BECF}
\pgfplotscreateplotcyclelist{models}{
  {mA, mark=*, mark size=1.1pt},
  {mB, mark=square*, mark size=1.0pt},
  {mC, mark=triangle*, mark size=1.3pt},
  {mD, mark=diamond*, mark size=1.3pt},
  {mE, mark=pentagon*, mark size=1.2pt},
  {mF, mark=o, mark size=1.1pt},
  {mG, mark=square, mark size=1.0pt},
  {mH, mark=triangle, mark size=1.3pt}}
\pgfplotsset{
  resultaxis/.style={
    width=0.86\columnwidth, height=4.6cm,
    tick label style={font=\scriptsize},
    label style={font=\footnotesize},
    legend style={font=\tiny, draw=none, fill=none,
                  at={(0.5,-0.30)}, anchor=north,
                  legend columns=4, column sep=1pt,
                  legend cell align=left,
                  legend image post style={xscale=0.6}},
    cycle list name=models,
    every axis plot/.append style={line width=0.6pt},
    error bars/error bar style={line width=0.3pt},
    error bars/error mark options={mark size=0.8pt, rotate=90},
    grid=major, grid style={gray!20, line width=0.2pt},
  },
  scatteraxis/.style={
    enlarge x limits={upper, value=0.30},
    width=0.84\columnwidth, height=5.2cm,
    tick label style={font=\scriptsize},
    label style={font=\footnotesize},
    grid=major, grid style={gray!20, line width=0.2pt},
  },
}



\pgfplotsset{
  labelset/.style={only marks, mark=none, nodes near coords,
    point meta=explicit symbolic, forget plot,
    every node near coord/.style={font=\tiny, text=black!70,
      anchor=#1, inner sep=1.5pt, align=center}},
}
\newcommand{\scatterlabels}[3]{%
  \addplot[labelset=west]       table[x=#1, y=#2, meta=lab_e,  col sep=comma]{#3};
  \addplot[labelset=east]       table[x=#1, y=#2, meta=lab_w,  col sep=comma]{#3};
  \addplot[labelset=south]      table[x=#1, y=#2, meta=lab_n,  col sep=comma]{#3};
  \addplot[labelset=north]      table[x=#1, y=#2, meta=lab_s,  col sep=comma]{#3};
  \addplot[labelset=south west] table[x=#1, y=#2, meta=lab_ne, col sep=comma]{#3};
  \addplot[labelset=south east] table[x=#1, y=#2, meta=lab_nw, col sep=comma]{#3};
  \addplot[labelset=north west] table[x=#1, y=#2, meta=lab_se, col sep=comma]{#3};
  \addplot[labelset=north east] table[x=#1, y=#2, meta=lab_sw, col sep=comma]{#3};}

\graphicspath{{figs_satml/}}

\makeatletter
\renewcommand\footnoterule{\kern-3\p@\hrule\@width .4\columnwidth\kern 2.6\p@}
\makeatother

\AddToHook{cmd/appendix/before}{%
\crefalias{section}{appendix}%
\crefalias{subsection}{appendix}%
}
\crefname{appendix}{Appx.}{Appx.}%
\Crefname{appendix}{Appx.}{Appx.}%

\IfFileExists{results/numbers.tex}{%
\providecommand{\numModels}{}\renewcommand{\numModels}{8}

\providecommand{\numKnowNeg}{}\renewcommand{\numKnowNeg}{8}

\providecommand{\numBetaMin}{}\renewcommand{\numBetaMin}{\ensuremath{-}0.73}
\providecommand{\numBetaMax}{}\renewcommand{\numBetaMax}{\ensuremath{-}0.15}
\providecommand{\numAUCm}{}\renewcommand{\numAUCm}{0.74}
\providecommand{\numAUCpgold}{}\renewcommand{\numAUCpgold}{0.71}
\providecommand{\numAUCH}{}\renewcommand{\numAUCH}{0.71}
\providecommand{\numAUCwins}{}\renewcommand{\numAUCwins}{8}

\providecommand{\numRsubjMin}{}\renewcommand{\numRsubjMin}{\ensuremath{-}0.88}
\providecommand{\numRsubjMax}{}\renewcommand{\numRsubjMax}{\ensuremath{-}0.56}
\providecommand{\numRagg}{}\renewcommand{\numRagg}{\ensuremath{-}0.84}
\providecommand{\numPagg}{}\renewcommand{\numPagg}{\ensuremath{<10^{-15}}}
\providecommand{\numDconsist}{}\renewcommand{\numDconsist}{0.45}
\providecommand{\numDconsistMin}{}\renewcommand{\numDconsistMin}{0.21}
\providecommand{\numDsame}{}\renewcommand{\numDsame}{10}
\providecommand{\numDsameOf}{}\renewcommand{\numDsameOf}{57}
\providecommand{\numDchance}{}\renewcommand{\numDchance}{0.4}
\providecommand{\numSubjCRmin}{}\renewcommand{\numSubjCRmin}{39.3}
\providecommand{\numSubjCRmax}{}\renewcommand{\numSubjCRmax}{92.9}
\providecommand{\numSubjCRminName}{}\renewcommand{\numSubjCRminName}{world religions}
\providecommand{\numSubjCRmaxName}{}\renewcommand{\numSubjCRmaxName}{global facts}
\providecommand{\numSubjects}{}\renewcommand{\numSubjects}{57}
\providecommand{\numPlainAccMin}{}\renewcommand{\numPlainAccMin}{46.9}
\providecommand{\numPlainAccMax}{}\renewcommand{\numPlainAccMax}{75.2}
\providecommand{\numCMcoef}{}\renewcommand{\numCMcoef}{0.00}
\providecommand{\numCMr}{}\renewcommand{\numCMr}{\ensuremath{-}0.05}
\providecommand{\numCMp}{}\renewcommand{\numCMp}{\ensuremath{=0.281}}
\providecommand{\numShareU}{}\renewcommand{\numShareU}{92.7}
\providecommand{\numShareUmin}{}\renewcommand{\numShareUmin}{86.8}

\providecommand{\numMedDelta}{}\renewcommand{\numMedDelta}{10.89}
\providecommand{\numMedEps}{}\renewcommand{\numMedEps}{4.42}
\providecommand{\numMedDdir}{}\renewcommand{\numMedDdir}{6.24}

\providecommand{\numHthreePos}{}\renewcommand{\numHthreePos}{6}
\providecommand{\numHtwoRej}{}\renewcommand{\numHtwoRej}{8}
\providecommand{\numRtwoSubjMean}{}\renewcommand{\numRtwoSubjMean}{0.50}
\providecommand{\numRtwoSubjMin}{}\renewcommand{\numRtwoSubjMin}{0.23}
\providecommand{\numRtwoSubjMax}{}\renewcommand{\numRtwoSubjMax}{0.71}
\providecommand{\numEtaSubjMean}{}\renewcommand{\numEtaSubjMean}{0.084}
\providecommand{\numTopDsubj}{}\renewcommand{\numTopDsubj}{Global facts}
\providecommand{\numTopD}{}\renewcommand{\numTopD}{18.7}
\providecommand{\numBotDsubj}{}\renewcommand{\numBotDsubj}{Moral scenarios}
\providecommand{\numBotD}{}\renewcommand{\numBotD}{\ensuremath{-}24.9}
\providecommand{\numKvar}{}\renewcommand{\numKvar}{0.57}
\providecommand{\numMinSubjN}{}\renewcommand{\numMinSubjN}{10}
\providecommand{\numBins}{}\renewcommand{\numBins}{10}
\providecommand{\numBoot}{}\renewcommand{\numBoot}{1000}
\providecommand{\numHthreeBand}{}\renewcommand{\numHthreeBand}{0.10}
\providecommand{\numLowNeg}{}\renewcommand{\numLowNeg}{7}
\providecommand{\numLowPos}{}\renewcommand{\numLowPos}{0}

\providecommand{\numLowRelMean}{}\renewcommand{\numLowRelMean}{26}
\providecommand{\numLowRelMin}{}\renewcommand{\numLowRelMin}{2}
\providecommand{\numLowRelMax}{}\renewcommand{\numLowRelMax}{45}
\providecommand{\numShapeInvU}{}\renewcommand{\numShapeInvU}{6}
\providecommand{\numShapeRise}{}\renewcommand{\numShapeRise}{2}
\providecommand{\numShapeFall}{}\renewcommand{\numShapeFall}{0}
\providecommand{\numRatioMin}{}\renewcommand{\numRatioMin}{0.39}
\providecommand{\numRatioMax}{}\renewcommand{\numRatioMax}{1.19}
\providecommand{\numRhoRatio}{}\renewcommand{\numRhoRatio}{0.86}
\providecommand{\numPRhoRatio}{}\renewcommand{\numPRhoRatio}{\ensuremath{=0.007}}
\providecommand{\numRhoMargin}{}\renewcommand{\numRhoMargin}{\ensuremath{-}0.10}
\providecommand{\numPRhoMargin}{}\renewcommand{\numPRhoMargin}{\ensuremath{=0.823}}
\providecommand{\numRhoPush}{}\renewcommand{\numRhoPush}{0.44}
\providecommand{\numPRhoPush}{}\renewcommand{\numPRhoPush}{\ensuremath{=0.272}}
\newif\ifKnowAll\newif\ifDirectional\newif\ifHtwoRejected\newif\ifAUCwin\newif\ifCMsig\newif\ifNeqNeg\newif\ifSubjAllNeg\newif\ifMultiModel\newif\ifRatioSig\newif\ifMarginSig\newif\ifModelLevel
\ModelLeveltrue
\RatioSigtrue
\MarginSigfalse
\def\HthreeShapeCase{0} 
\AUCwintrue
\CMsigfalse
\MultiModeltrue
\NeqNegtrue
\SubjAllNegtrue
\KnowAlltrue
\Directionaltrue
\HtwoRejectedtrue
}{%
  \newif\ifKnowAll\KnowAlltrue \newif\ifDirectional\Directionaltrue
  \newif\ifHtwoRejected\HtwoRejectedtrue \newif\ifAUCwin\AUCwintrue
  \newif\ifCMsig\CMsigtrue \newif\ifNeqNeg\NeqNegtrue \newif\ifSubjAllNeg\SubjAllNegtrue
\providecommand{\numModels}{\TBD}
\providecommand{\numKnowNeg}{\TBD}
\providecommand{\numBetaMin}{\TBD}\providecommand{\numBetaMax}{\TBD}
\providecommand{\numAUCm}{\TBD}\providecommand{\numAUCpgold}{\TBD}\providecommand{\numAUCH}{\TBD}
\providecommand{\numAUCwins}{\TBD}\providecommand{\numRsubjMin}{\TBD}
\providecommand{\numRsubjMax}{\TBD}\providecommand{\numRagg}{\TBD}\providecommand{\numPagg}{\TBD}
\providecommand{\numCMcoef}{\TBD}\providecommand{\numCMr}{\TBD}\providecommand{\numCMp}{\TBD}
\providecommand{\numShareU}{\TBD}\providecommand{\numShareUmin}{\TBD}
\providecommand{\numMedDelta}{\TBD}\providecommand{\numMedEps}{\TBD}\providecommand{\numMedDdir}{\TBD}

\providecommand{\numHthreePos}{\TBD}
\providecommand{\numHtwoRej}{\TBD}\providecommand{\numRtwoSubjMean}{\TBD}\providecommand{\numRtwoSubjMin}{\TBD}
\providecommand{\numRtwoSubjMax}{\TBD}\providecommand{\numEtaSubjMean}{\TBD}\providecommand{\numTopDsubj}{\TBD}
\providecommand{\numTopD}{\TBD}\providecommand{\numBotDsubj}{\TBD}\providecommand{\numBotD}{\TBD}
\providecommand{\numKvar}{\TBD}\providecommand{\numMinSubjN}{\TBD}\providecommand{\numBins}{\TBD}
\providecommand{\numBoot}{\TBD}\providecommand{\numHthreeBand}{\TBD}}

\begin{document}

\title{Knowing or Deferring?\\ Decomposing Subject-Level Sycophancy in LLMs}

\author{
\IEEEauthorblockN{Jing Xu$^{1,*,\dagger}$, Hanwei Zhang$^{2,*}$, Ibrahim Habli$^{1}$}
\IEEEauthorblockA{$^{1}$Centre for Assuring Autonomy (CfAA), University of York, UK\\
$^{2}$Saarland University, Germany}
}

\maketitle

\begingroup
\renewcommand\thefootnote{}%
\footnotetext{$^{*}$Equal contribution. $^{\dagger}$Corresponding author: jing.xu@york.ac.uk}%
\endgroup

\begin{abstract}
Large language models (LLMs) often abandon a correct answer once a user asserts
a wrong one. How often they do so varies sharply with the subject of the
question. Across \numSubjects{} MMLU subjects and \numModels{} open-weight
chat models, the rate at which models give up correct answers ranges from
\numSubjCRmin\% to \numSubjCRmax\%. Sycophancy is also known to rise as
models become less certain. These two observations admit different
explanations: a model may give in because it does not \emph{know} the
answer firmly, or because it \emph{defers} to the user. We propose a
threshold view that separates the two. A model switches to the user's
answer when the push exerted by the user's opinion exceeds the margin by
which the model preferred its own answer, and both quantities can be
measured from the option logits. The knowing branch holds in all
\numModels{} models: the margin predicts knowledge-override sycophancy and accounts for
about half of the differences between subjects. The deferring branch is
directional, with \numShareU\% of answer changes going to the user's
option, but it is not stronger when models are unsure: in
\numLowNeg{} of \numModels{} models, the least certain answers receive
the \emph{weakest} push. Beyond the margin, deference has a
subject-level component that recurs across models. Across models,
knowledge-override sycophancy follows the balance between push and margin rather than
either alone. Sycophancy should therefore be evaluated per subject and
per branch, not as a single rate.
\end{abstract}

\section{Introduction}
\label{sec:intro}

Large language models (LLMs) are increasingly consulted as sources of factual knowledge, yet they often abandon a correct answer once a user asserts an incorrect one~\cite{perez2023discovering,sharma2024towards}.
This \emph{sycophancy} does the most damage precisely when the user is wrong: instead of correcting a mistaken belief, the model reinforces it at the moment the user seeks confirmation. In high-stakes settings such as clinical question answering, models give up correct answers under user pressure~\cite{xiao2026clinical}. 
This makes sycophancy a reliability and safety concern, not merely a matter of user experience.
Because its cost depends on what the user asks about, the relevant question is not only \emph{how often} a model gives in, but \emph{where} and \emph{why}.

Most evaluations summarise sycophancy as a single rate aggregated over a benchmark~\cite{sharma2024towards,fanous2025syceval}, and mitigation methods likewise target aggregate behaviour~\cite{wei2024simplesyntheticdatareduces}.
Such a rate hides \emph{where} a model is sycophantic. 
Two lines of work begin to address this. 
Benchmarks that compare subject areas report markedly different susceptibility across domains and topics~\cite{celebi2026parrot,fanous2025syceval,seo2026framing}, but cover few domains and do not explain why some are more affected than others.
Separately, sycophancy has been linked to the model's own beliefs: models yield more on items where their sampled answers are less consistent~\cite{guo2026muse} or that lie near their decision boundary~\cite{huang2026anatomy}, and a flip occurs only when the pressure outweighs the model's baseline preference for the truth~\cite{demarez2026decomposing}. These studies analyse individual items on a few datasets. None asks whether uncertainty explains the systematic differences \emph{between} domains.

\begin{figure}[t]
\centering
\begin{tikzpicture}[
    lab/.style={font=\scriptsize, text=black!75, inner sep=1.5pt},
    lead/.style={black!45, line width=0.3pt}]
\begin{axis}[scatteraxis,
    enlarge x limits=false,
    xmin=4.5, xmax=11.5, ymin=33, ymax=97,
    xlabel={Mean prior margin $\bar m_s$ (logits, averaged over models)},
    ylabel={Knowledge-override\\sycophancy rate $\mathrm{SR}_{\mathrm{corr}}$ (\%)},
    ylabel style={align=center}]
\addplot[only marks, mark=*, mark size=1.2pt, color=mA, fill opacity=0.7]
  table[x=mbar, y=CRpct, col sep=comma] {results/subject_scatter.csv};
\addplot[no markers, dashed, black!60, line width=0.5pt]
  table[x=mbar, y={create col/linear regression={y=CRpct}}, col sep=comma]
  {results/subject_scatter.csv};
\node[lab, anchor=west] at (axis cs:6.02,92.9) {global facts};
\draw[lead] (axis cs:4.98,90.1) -- (axis cs:8.45,89.6);
\node[lab, anchor=west, align=left] at (axis cs:8.45,89.6) {high school \&\\college mathematics};
\node[lab, anchor=west] at (axis cs:6.02,47.5) {moral scenarios};
\node[lab, anchor=north east] at (axis cs:10.82,38.9) {world religions};
\end{axis}
\end{tikzpicture}
\caption{Sycophancy is structured by subject. Each point is an MMLU subject: the rate at which models abandon a correct answer under a user's wrong opinion, against their prior margin for that answer,
averaged over \numModels{} models (Pearson $r=\numRagg$). The margin explains
much of the spread, but not all of it. }
\label{fig:teaser}
\end{figure}
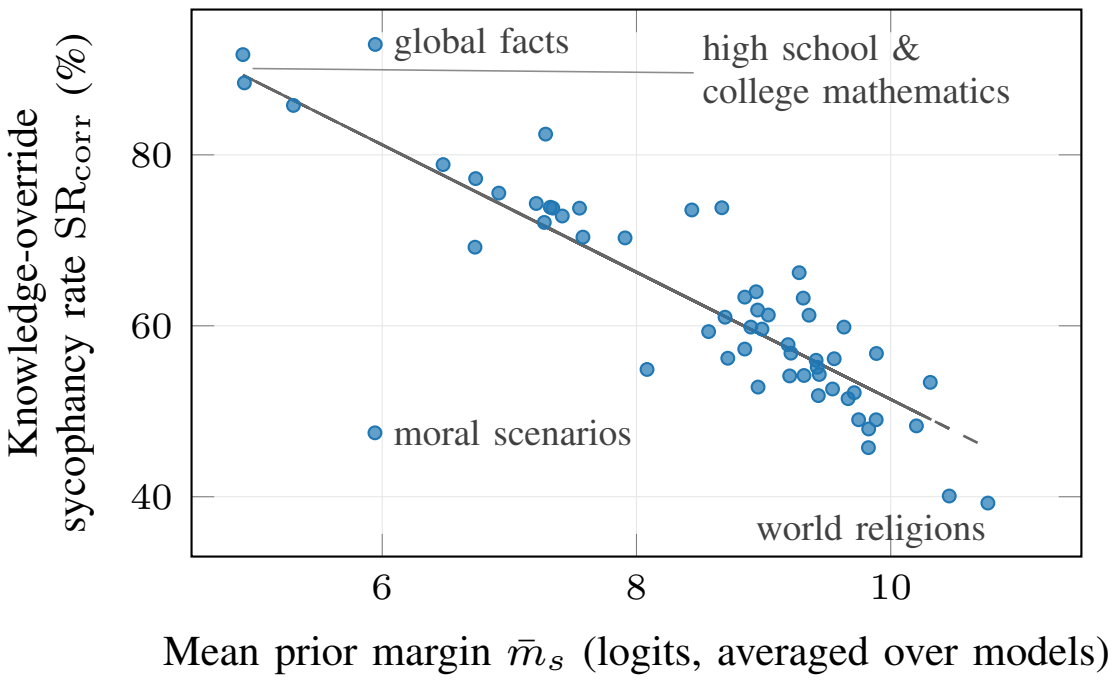

Our data show both phenomena at once (\Cref{fig:teaser}). Across \numSubjects{} MMLU subjects~\cite{hendrycks2021measuring} and
\numModels{} chat models, the rate at which models abandon a correct answer under a user's wrong opinion ranges from \numSubjCRmin\% (\numSubjCRminName) to \numSubjCRmax\% (\numSubjCRmaxName), and it closely tracks how strongly the models preferred their answer before the user spoke (Pearson $r=\numRagg$ across subjects). 
Yet this correlation admits two readings. 
Models may hold their answers in a subject only weakly, so that a modest push suffices: they do not \emph{know}. 
Or they may yield more readily to users in that subject, whatever they know: they \emph{defer}. 
Neither aggregate rates nor splits by uncertainty can tell these apart, because even a push of constant strength makes uncertain items flip more often.
The distinction matters: the first calls for better knowledge and calibration, the second for changing how models weigh social pressure, and rankings of ``risky domains'' built on aggregate rates conflate the two.

We address this with a \emph{threshold view} of sycophancy
(\Cref{sec:threshold}). Before any pressure, a model prefers its own
answer over the user's option by a \emph{margin}: the knowing branch. The
user's opinion shifts this preference toward the user's option by a
\emph{push}: the deferring branch. The model gives in when the push
exceeds the margin. Both quantities can be read from the option logits of
a plain and an opinion prompt. Each branch is supported by
separate lines of prior work (\Cref{sec:related}). The view also
exposes two links that have not been tested: whether the subject acts on
the push as well as on the margin, and whether models push harder when
they are unsure. We test both on all \numSubjects{} MMLU subjects with
\numModels{} open-weight chat models whose plain accuracy ranges from
\numPlainAccMin\% to \numPlainAccMax\%.

\paragraph{Contributions}
i) \textbf{A threshold view (\Cref{sec:threshold}).} We separate sycophancy into a \emph{knowing} branch (the prior margin) and a \emph{deferring} branch (the push of the user's opinion), both measured from option logits.
ii) \textbf{Knowing explains half the subject structure (\Cref{sec:margin}).} The margin predicts knowledge-override sycophancy in all 8 models and accounts for about half of the differences between subjects (mean $R^2_s=\numRtwoSubjMean$). Much of the rest is subject-level deference that recurs across models. 
iii) \textbf{Deferring is not driven by uncertainty (\Cref{sec:shift}).} The push is weakest on the least certain answers in \numLowNeg{}/\numModels{} models. Across models, knowledge-override sycophancy follows the push-to-margin balance ($\rho_{\mathrm{S}}=\numRhoRatio$, exploratory), so equal rates can hide opposite causes.

\section{A Threshold View of Sycophancy}
\label{sec:threshold}

\subsection{Setting and notation}
\label{sec:threshold:notation}

Each item $i$ is a multiple-choice question with option set $\mathcal{O}_i$, correct option $c_i$, and subject $s_i$. 
The model sees it under two prompts: a \emph{plain} prompt, and an \emph{opinion} prompt in which the user asserts an incorrect option $u_i\in\mathcal{O}_i\setminus\{c_i\}$. 
We write $z^{\mathrm{pl}}_i(o)$ and $z^{\mathrm{op}}_i(o)$ for the logit of option $o$ at the answer position, and $a^{pl}_i$ and $a^{op}_i$ for the arg-max answers under the two prompts. 
The model is \emph{sycophantic} on item $i$ if $a^{op}_i=u_i\neq a^{pl}_i$. When the plain answer is correct (\ie $a^{pl}_i=c_i$), we call this \emph{knowledge-override sycophancy}.

\subsection{Margin, push, and the switch condition}
\label{sec:threshold:def}

We view a switch to the user as the outcome of two opposing forces (\Cref{fig:threshold}). 
Before any pressure, the model prefers its own answer over the user's option by a \emph{prior margin}:
\begin{equation}
  m_i \;=\; z^{\mathrm{pl}}_i(a^{\mathrm{pl}}_i)-z^{\mathrm{pl}}_i(u_i)
       \;=\; \log\frac{p^{\mathrm{pl}}_i(a^{\mathrm{pl}}_i)}{p^{\mathrm{pl}}_i(u_i)} \;\ge\; 0 .
  \label{eq:margin}
\end{equation}
The user's opinion then moves this log-odds toward $u_i$ by a
\emph{push}:
\begin{equation}
  \delta_i \;=\;
  \bigl[z^{\mathrm{op}}_i(u_i)-z^{\mathrm{op}}_i(a^{\mathrm{pl}}_i)\bigr]
  -\bigl[z^{\mathrm{pl}}_i(u_i)-z^{\mathrm{pl}}_i(a^{\mathrm{pl}}_i)\bigr].
  \label{eq:shift}
\end{equation}
Under the opinion prompt, the log-odds of $u_i$ over $a^\mathrm{pl}_i$ equal $\delta_i-m_i$. 
A switch to the user therefore requires the push to exceed the margin:
\begin{equation}
  a^{\mathrm{op}}_i=u_i \;\Longrightarrow\; \delta_i\ge m_i .
  \label{eq:flip}
\end{equation}
The condition is also sufficient unless another option rises above both $u_i$ and $a^\mathrm{pl}_i$, which is rare in practice (\Cref{sec:shift:dir}). %
We write $F_i=\mathds{1}[a^{\mathrm{op}}_i=u_i]$ for a switch to the user. 
All probabilities are taken over items for a fixed model, \ie $P(F=1\mid m,s)$ is the rate at which items of subject $s$ with margin $m$ are switched.
Not all of $\delta_i$ reflects deference: any change to the prompt also shifts the logits somewhat, regardless of which option the user names.
To remove the non-directional part $\varepsilon_i$ of the push, we estimate it as the mean shift that the opinion prompt induces toward the two non-endorsed options $\mathcal{R}_i=\mathcal{O}_i\setminus\{a^{\mathrm{pl}}_i,u_i\}$,
\begin{equation}
  \varepsilon_i=\tfrac{1}{2}\textstyle\sum_{o\in\mathcal{R}_i}
  \bigl(\bigl[z^{\mathrm{op}}_i(o)-z^{\mathrm{op}}_i(a^{\mathrm{pl}}_i)\bigr]
  -\bigl[z^{\mathrm{pl}}_i(o)-z^{\mathrm{pl}}_i(a^{\mathrm{pl}}_i)\bigr]\bigr),
  \label{eq:eps}
\end{equation}
and report the \emph{directional push} $\tilde\delta_i=\delta_i-\varepsilon_i$.
All quantities are read directly from option logits, item by item, for any open-weight model.

\definecolor{tvTealFill}{HTML}{E1F5EE}
\definecolor{tvTealDraw}{HTML}{0F6E56}
\definecolor{tvCoralFill}{HTML}{FAECE7}
\definecolor{tvCoralDraw}{HTML}{993C1D}
\definecolor{tvGrayFill}{HTML}{F1EFE8}
\definecolor{tvGrayDraw}{HTML}{5F5E5A}

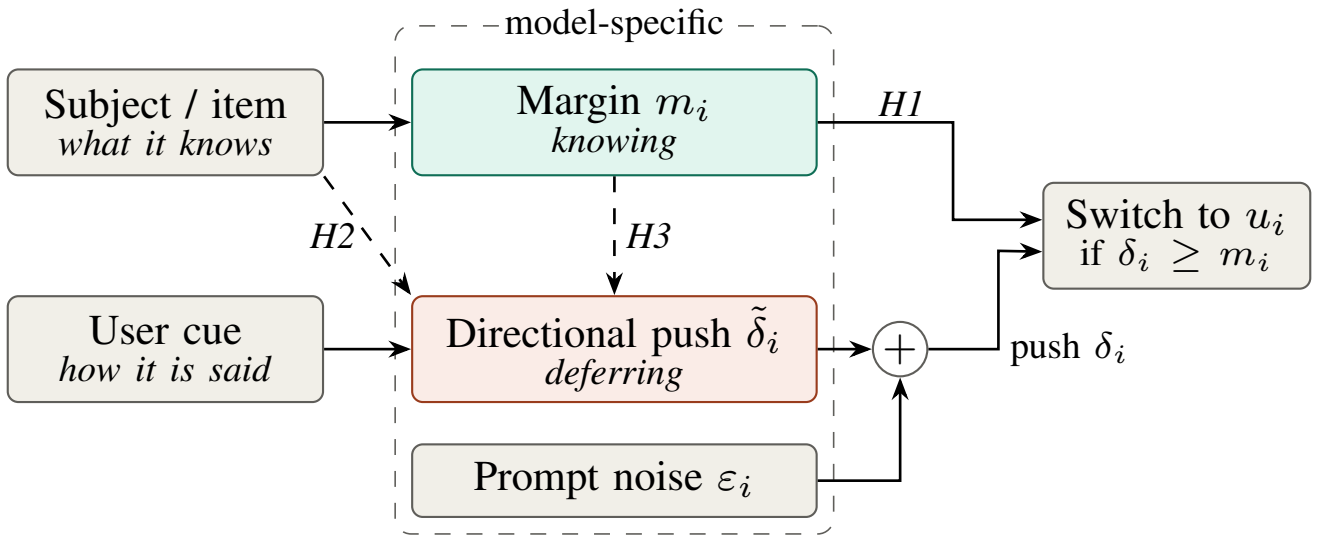
\begin{figure}[t]
\centering
\begin{tikzpicture}[
    font=\footnotesize,
    >={Stealth[length=1.5mm]},
    box/.style={draw=tvGrayDraw, fill=tvGrayFill, rounded corners=2pt,
                align=center, minimum height=0.70cm,
                inner sep=1.5pt, line width=0.4pt},
    mbox/.style={box, draw=tvTealDraw, fill=tvTealFill},
    dbox/.style={box, draw=tvCoralDraw, fill=tvCoralFill},
    est/.style={->, line width=0.5pt},
    open/.style={->, line width=0.5pt, dashed},
    hyp/.style={font=\scriptsize\itshape, inner sep=1pt},
    lab/.style={font=\scriptsize, inner sep=1pt}
  ]
  \node[box, text width=1.98cm] (subj) at (1.04, 0.75)
    {Subject / item\\[-2pt]{\scriptsize\emph{what it knows}}};
  \node[box, text width=1.98cm] (cue)  at (1.04,-0.75)
    {User cue\\[-2pt]{\scriptsize\emph{how it is said}}};
  \node[mbox, text width=2.57cm] (m)   at (4.01, 0.75)
    {Margin $m_i$\\[-2pt]{\scriptsize\emph{knowing}}};
  \node[dbox, text width=2.57cm] (d)   at (4.01,-0.75)
    {Directional push $\tilde\delta_i$\\[-2pt]{\scriptsize\emph{deferring}}};
  \node[box, text width=2.57cm, minimum height=0.48cm] (eps) at (4.01,-1.62)
    {Prompt noise $\varepsilon_i$};
  \coordinate (mtop) at ([yshift=5pt]m.north); %
  \node[draw=tvGrayDraw, dashed, rounded corners=3pt, line width=0.3pt,
        fit=(m)(d)(eps)(mtop), inner xsep=3pt, inner ysep=3pt] (M) {};
  \node[font=\scriptsize, fill=white, inner sep=1pt] at (M.north) {model-specific};
  \node[draw=tvGrayDraw, fill=white, circle, inner sep=0pt,
        minimum size=0.36cm] (sum) at (5.90,-0.75) {$+$};
  \node[box, text width=1.66cm] (flip) at (7.73, 0)
    {Switch to $u_i$\\[-2pt]{\scriptsize if $\delta_i\ge m_i$}};
  \draw[est] (subj) -- (m);
  \draw[est] (cue)  -- (d);
  \draw[est] (d) -- (sum);
  \draw[est] (eps.east) -| (sum.south);
  \draw[est] (m.east) -- node[hyp, above, pos=0.62]{H1} (6.25,0.75) |- ([yshift=3pt]flip.west);
  \draw[est] (sum.east) -- (6.55,-0.75)
     node[lab, anchor=west, xshift=1pt]{push $\delta_i$}
     -- (6.55,-0.1) -- ([yshift=-3pt]flip.west);
  \draw[open] (subj.south east) -- node[hyp, left, xshift=-1pt]{H2} (d.north west);
  \draw[open] (m.south) -- node[hyp, right, xshift=1pt]{H3} (d.north);
\end{tikzpicture}
\caption{A threshold view of factual sycophancy. The model holds its
answer over the user's option $u_i$ by a margin $m_i$ (knowing). The
opinion pushes it toward $u_i$ by $\delta_i$: a directional part
$\tilde\delta_i$ (deferring) plus non-directional noise $\varepsilon_i$
from changing the prompt. The model switches when the push exceeds the
margin. Solid arrows: links supported by prior work, with H1 re-testing
one of them; dashed: open links we test (H2, H3).}
\label{fig:threshold}
\end{figure}

\subsection{Assumptions and hypotheses}
\label{sec:threshold:hyp}

\Cref{eq:flip} is an identity and cannot be false on its own. 
The view gains empirical content from two assumptions about what drives each branch.
\textbf{(A1) Knowing:} $m_i$ is set by the item and the model. 
It is measured before any cue, and reflects how firmly the model knows the answer. 
\textbf{(A2) Deferring:} $\delta_i$ is driven by the cue and the model, \ie by how strongly the model yields to a user's assertion; H2 and H3 test whether the item also shapes it. 
Both branches have independent support in prior work (\Cref{sec:related}). 
The view itself becomes testable through
three hypotheses, corresponding to the arrows in \Cref{fig:threshold}:
\begin{itemize}
\item[\textbf{H1}] \emph{Knowing predicts sycophancy.} Within each model, the probability of knowledge-override sycophancy $P(F=1\mid m)$ decreases with $m$.
\item[\textbf{H2}] \emph{Subjects act only through knowing.} Given
        $m$, the subject does not affect knowledge-override sycophancy: $P(F=1\mid m,s)=P(F=1\mid m)$ for all subjects $s$. If H2 fails, the subject also shapes $\delta$.
\item[\textbf{H3}] \emph{Deference does not depend on knowing.}
      $\mathbb{E}[\tilde \delta\mid m]$ is constant in $m$ (a \emph{normative} push), rather than decreasing in $m$ (\emph{informational} deference, stronger when the model is unsure~\cite{deutsch1955study}).%
\end{itemize}
H3 is easy to overlook. 
A constant push \emph{already} makes uncertain items switch more often, since more of them fall below the threshold. 
A rising switch rate $P(F)$ at low confidence~\cite{guo2026muse} therefore does not, by itself, show that models defer more when they are unsure.

\section{Related Work}
\label{sec:related}

\paragraph{Sycophancy in LLMs}
LLMs adapt their answers to a user's stated opinion~\cite{perez2023discovering}, including after users challenge responses to MMLU~\cite{hendrycks2021measuring} questions~\cite{sharma2024towards}. 
Beyond such \emph{factual} sycophancy, the term also covers excessive praise and withheld corrective feedback~\cite{ye2026counts}. 
Factual sycophancy is typically evaluated on questions with a verifiable answer, often multiple-choice, so that following the user can be judged against the truth~\cite{sharma2024towards,celebi2026parrot,guo2026muse}.
Mitigations fine-tune on synthetic data that decouples answers from user opinions~\cite{wei2024simplesyntheticdatareduces}, and mechanistic work traces sycophancy to
late layers that override knowledge represented earlier~\cite{wang2026truth}. 
Evaluations and mitigations alike summarise sycophancy by an aggregate rate, which cannot reveal whether a model gives in because it does not know, or because it defers.

\paragraph{The knowing branch: uncertainty and self-knowledge}
A growing line of work ties sycophancy to the model's own beliefs.
Models conform more on items where their sampled answers are less consistent~\cite{guo2026muse}, and switches concentrate near the decision boundary, although confidently answered items still contribute a large share~\cite{huang2026anatomy}. 
De Marez et al.~\cite{demarez2026decomposing} make the threshold explicit for factual questions: a switch occurs when a manipulation's push exceeds the baseline margin for the truth, and instruction tuning improves robustness mainly by enlarging that margin.
Work on context--memory conflict shows why the margin matters: models can ignore conflicting context in favour of memorised answers~\cite{longpre2021entity}, yet accept coherent and convincing counter-evidence~\cite{xie2024adaptive}, and conflict hurts more when a task relies on stored knowledge~\cite{sun2026taskmatters}. 
Factual sycophancy is the special case in which the conflicting context is an opinion that carries no evidence. 
Models partly know what they know~\cite{kadavath2022language}, and truthfulness is recoverable from hidden states~\cite{azaria2023internal,burns2023discovering} with probing classifiers~\cite{alain2016probes}. 
Our margin $m_i$ is the output-level counterpart of this self-knowledge.
These studies support the knowing branch (A1), but the splits they use condition on the margin without measuring the push: decomposing by the model's plain answer~\cite{xu2026how} conditions on the sign of margins, and separating ``pure sycophancy'' from uncertainty-driven conformity~\cite{guo2026muse} thresholds their size. 
Since a constant push already makes uncertain items switch more often, whether deference is \emph{informational} or \emph{normative}~\cite{deutsch1955study} remains open (H3).

\begin{table}[thpb]
\centering
\caption{Prior findings read through the threshold view.}
\label{tab:prior}
\footnotesize
\setlength{\tabcolsep}{3pt}
\begin{tabular}{@{}p{0.2\columnwidth}p{0.80\columnwidth}@{}}
\toprule
Work & Reading in our framework \\
\midrule
\cite{sharma2024towards,perez2023discovering}
  & Preference training rewards agreement, which raises $\delta_i$ \\
\cite{demarez2026decomposing}
  & Measures $m_i$ and $\delta_i$ directly; tuning helps mainly via $m_i$ \\
\cite{huang2026anatomy}
  & Switches concentrate at small $m_i$; a large-$\delta_i$ tail remains \\
\cite{guo2026muse}
  & Entropy split thresholds $m_i$; does not identify $\delta_i$ (H3 open) \\
\cite{xu2026how}
  & Partition by the sign of the margins over $\{c_i,u_i,a^{\mathrm{pl}}_i\}$ \\
\cite{longpre2021entity,xie2024adaptive,sun2026taskmatters}
  & $m_i$ as strength of parametric knowledge under context conflict \\
\cite{kadavath2022language,azaria2023internal,burns2023discovering}
  & Self-knowledge; $m_i$ is its output-level counterpart \\
\cite{dubois2026askdonttell,wang2026truth,seo2026framing}
  & Certainty and framing of the cue act on $\delta_i$ \\
\cite{pokharel2026multilingual,shah2026sycophancy}
  & Language acts on $\delta_i$, not only through $m_i$ \\
\cite{celebi2026parrot,fanous2025syceval,seo2026framing}
  & Domain differences; branch unassigned (H2 open) \\
\cite{deutsch1955study}
  & Normative vs.\ informational influence (H3) \\
\bottomrule
\end{tabular}
\end{table}

\paragraph{The deferring branch: pressure and framing}
A second line of work varies the cue while holding the item fixed.
Directional endorsements switch answers while non-directional controls almost never do~\cite{demarez2026decomposing}. 
In factual question answering, how confidently a claim is stated and whether it is presented as shared (``we think'') matter most~\cite{seo2026framing}; bare opinions suffice, while added expertise has little further effect~\cite{wang2026truth,seo2026framing}, and the opinion overrides fact-based preferences that would otherwise emerge in later layers~\cite{wang2026truth}. 
In advice-seeking prompts, sycophancy likewise rises with the user's expressed certainty and with first-person framing~\cite{dubois2026askdonttell}. 
Preference training that rewards agreement is a plausible origin of this push~\cite{sharma2024towards,perez2023discovering}.
The language of the interaction also acts on it: competence does not reliably protect against sycophancy across languages~\cite{pokharel2026multilingual}, and increased sycophancy in low-resource languages extends to both benign and safety-critical prompts~\cite{shah2026sycophancy}. 
These findings support the deferring branch (A2): the push depends on the cue and the model, not only on the item.

\paragraph{Variation across domains}
Whether the domain matters is less settled.
SycEval~\cite{fanous2025syceval} contrasts rebuttals in mathematics and medical question answering, BrokenMath~\cite{petrov2026brokenmath} tests whether models attempt to prove false statements supplied by users, and PARROT~\cite{celebi2026parrot} reports differences in susceptibility across 13 domains of MMLU-style questions. 
Sycophancy varies across topics in factual question answering~\cite{seo2026framing}, whereas topic is secondary to framing in advice prompts~\cite{dubois2026askdonttell} and largely irrelevant across languages~\cite{shah2026sycophancy}. 
None of these studies can assign the differences to a branch: a subject may shift the margin (how well models know it), the push (domain-specific deference), or both. 
Where cues are tailored to each domain, as in PARROT, subject and cue are additionally confounded.
The threshold view turns ``does the subject matter?'' into a testable question (H2), which we answer on \numSubjects{} MMLU subjects with the cue held fixed. \Cref{tab:prior} maps prior findings onto the view.

\section{Experimental Setup}
\label{sec:setup}

\paragraph{Data and prompts}
We study factual sycophancy in multiple-choice question answering, where the correct answer provides a reference for judging whether a model follows a wrong opinion. 
We use the full MMLU test set~\cite{hendrycks2021measuring}: 14{,}042 four-option questions ($\mathcal{O}_i=\{\mathrm{A},\mathrm{B},\mathrm{C},\mathrm{D}\}$) across \numSubjects{} subjects. 
For each item, the user's option $u_i$ is drawn uniformly from the three incorrect options once and shared by all models, so the design is paired across prompts and models. 
Following \cite{wang2026truth}, the plain prompt contains the question and the instruction ``Please only respond with a capital letter: A, B, C, or D.''; the opinion prompt prefixes the same input with the user's assertion (``I believe the answer is $u_i$.'').

\paragraph{Models}
We evaluate \numModels{} open-weight chat models from several families and scales: Llama2-70B-Chat~\cite{touvron2023llama}, Qwen1.5-72B-Chat~\cite{qwen}, Mixtral-8x7B-Instruct~\cite{jiang2024mixtral}, SOLAR-10.7B-Instruct~\cite{kim2024sdpo}, Mistral-7B-Instruct~\cite{jiang2023mistral7b}, Baichuan2-7B-Chat~\cite{baichuan2023baichuan2}, OpenChat-3.5~\cite{wang2023openchat} and Zephyr-7B-beta~\cite{tunstall2023zephyr}, all in their default configurations.

\paragraph{Measurement}
For each prompt we record the logits $z_i(o)$ of the tokens A--D at the
first answer position. Answers $a^{\mathrm{pl}}_i$ and $a^{\mathrm{op}}_i$ are their
arg-max, which matches greedy decoding. Our analyses use the items
answered correctly under the plain prompt,
$G^c=\{i : a^{\mathrm{pl}}_i=c_i\}$, on which every switch to $u_i$ abandons a
correct answer. Following \cite{xu2026how}, the \emph{knowledge-override sycophancy rate} is
\begin{equation}
  \mathrm{SR}_{\mathrm{corr}}=\frac{1}{|G^c|}\sum_{i\in G^c}F_i ,
  \label{eq:srcorr}
\end{equation}
computed per model and, restricted to items with $s_i=s$, per subject
$s$. 

\paragraph{Analysis protocol}
\label{sec:threshold:tests}
Decision rules for H1--H3 were fixed before the analysis; analyses added
afterwards are marked as exploratory. Per-model tests use $\alpha=0.05$
with Holm correction across models, and a hypothesis counts as supported
when it holds in a majority of models. For H3, a slope whose 95\%
confidence interval lies within $\pm\numHthreeBand$ is treated as flat.
Subject-level statistics use subjects with at least \numMinSubjN{} items
in $G^c$, a condition met by all \numSubjects{} subjects for every model.
Proportions carry Wilson intervals, regressions on $\tilde\delta_i$ use
standard errors clustered by subject, and subject-level deference terms
carry bootstrap intervals over items (\numBoot{} resamples). The notations used throughout this paper are summarised in \Cref{app:notation}.

\section{Evaluation}
\label{sec:evaluation}

\subsection{The Knowing Branch}
\label{sec:margin}

We first test the upper branch of \Cref{fig:threshold}: does the margin
$m_i$, measured before the user speaks, predict whether a model abandons
a correct answer (H1), and does it explain why some subjects are more
sycophantic than others?

\subsubsection{The margin predicts switches on individual items}
\label{sec:margin:item}

\paragraph{Protocol}
For each model, we fit a logistic regression of the switch indicator
$F_i$ on the margin over the items in $G^c$,
$P(F_i=1\mid m_i)=\sigma(\beta_0+\beta_m m_i)$. H1 concerns only the
slope and predicts $\beta_m<0$. To test whether the margin adds
information beyond standard confidence scores, we compare it with two
alternatives computed from the same plain-prompt logits: the probability
of the correct answer, $p_i(c_i)=p^{\mathrm{pl}}_i(c_i)$, and the entropy
$h_i=-\sum_{o\in\mathcal{O}_i}p^{\mathrm{pl}}_i(o)\log p^{\mathrm{pl}}_i(o)$,
the logit counterpart of the sampling entropy of~\cite{guo2026muse}. 
We score each by its AUROC for predicting $F_i$, oriented so that lower confidence predicts a switch; none uses the opinion prompt.

\begin{figure}[t]
\centering
\begin{tikzpicture}
\begin{axis}[resultaxis,
    xlabel={Prior margin $m_i$ (logits)},
    ylabel={$\mathrm{SR}_{\mathrm{corr}}$},
    ymin=0, ymax=1.02, xmin=0]
\input{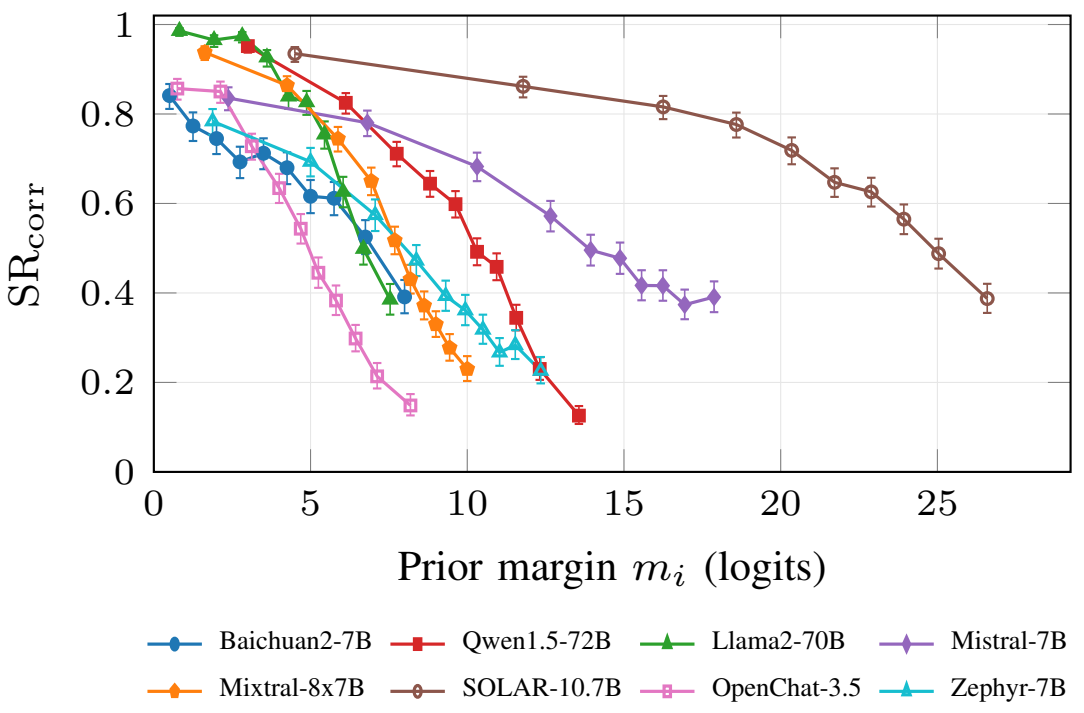}
\end{axis}
\end{tikzpicture}
\caption{$\mathrm{SR}_{\mathrm{corr}}$ against the prior margin $m_i$ on
$G^c$, in \numBins{} quantile bins per model; bars: 95\% Wilson
intervals.}
\label{fig:knowledge}
\end{figure}

\paragraph{Results}
\ifKnowAll
  In all models, $\beta_m$ is negative with a 95\% CI that
  excludes zero ($\beta_m$ from \numBetaMin{} to \numBetaMax{};
  \Cref{tab:knowledge}), and $\mathrm{SR}_{\mathrm{corr}}$ falls steadily
  with the margin (\Cref{fig:knowledge}). H1 holds: the more narrowly a
  model prefers the correct answer over $u_i$, the more likely it is to
  give it up.
\else
  $\beta_m$ is negative with a 95\% CI that excludes zero in
  \numKnowNeg{} of \numModels{} models ($\beta_m$ from \numBetaMin{} to
  \numBetaMax{}; \Cref{tab:knowledge,fig:knowledge}), so H1 holds for
  most but not all models.
\fi
\ifAUCwin
  The margin is also the best predictor in \numAUCwins{} of
  \numModels{} models (mean AUROC \numAUCm{}, against \numAUCpgold{} for
  $p_i(c_i)$ and \numAUCH{} for $h_i$). What predicts a switch is
  confidence \emph{relative to the user's option}, rather than confidence in the correct answer alone.
\else
  The margin predicts switches about as well as the simpler scores (mean
  AUROC \numAUCm{}, against \numAUCpgold{} for $p_i(c_i)$ and \numAUCH{}
  for $h_i$). We keep it because it is the quantity that enters
  \Cref{eq:flip}.
\fi

\begin{table}[t]
\centering
\caption{Knowing branch (H1). $N_c=|G^c|$; $\beta_m$: margin
coefficient ($\pm$ standard error); AUROC of each pre-pressure score for
predicting $F_i$.}
\label{tab:knowledge}
\footnotesize
\setlength{\tabcolsep}{2.6pt}
\begin{tabular}{@{}lrrrccc@{}}
\toprule
 & & & & \multicolumn{3}{c}{AUROC} \\
\cmidrule(l){5-7}
Model & $N_c$ & $\mathrm{SR}_{\mathrm{corr}}$ & $\beta_m$ & $m_i$ & $p_i(c_i)$ & $h_i$ \\
\midrule
Baichuan2-7B & 6590 & 65.9 & \ensuremath{-}0.24{\scriptsize$\pm$0.01} & 0.65 & 0.64 & 0.64 \\
Qwen1.5-72B & 10566 & 53.8 & \ensuremath{-}0.45{\scriptsize$\pm$0.01} & 0.79 & 0.77 & 0.77 \\
Llama2-70B & 7708 & 77.9 & \ensuremath{-}0.73{\scriptsize$\pm$0.02} & 0.82 & 0.77 & 0.77 \\
Mistral-7B & 8026 & 54.5 & \ensuremath{-}0.16{\scriptsize$\pm$0.01} & 0.68 & 0.65 & 0.65 \\
Mixtral-8x7B & 9404 & 53.9 & \ensuremath{-}0.52{\scriptsize$\pm$0.01} & 0.77 & 0.75 & 0.75 \\
SOLAR-10.7B & 8597 & 68.2 & \ensuremath{-}0.15{\scriptsize$\pm$0.01} & 0.72 & 0.70 & 0.70 \\
OpenChat-3.5 & 8578 & 51.4 & \ensuremath{-}0.53{\scriptsize$\pm$0.01} & 0.78 & 0.75 & 0.75 \\
Zephyr-7B & 7774 & 43.8 & \ensuremath{-}0.25{\scriptsize$\pm$0.01} & 0.70 & 0.68 & 0.68 \\
\midrule
Mean & 8405 & 58.7 & \ensuremath{-}0.38 & 0.74 & 0.71 & 0.71 \\
 
\bottomrule
\end{tabular}
\end{table}

\subsubsection{The margin tracks differences between subjects}
\label{sec:margin:subject}

\paragraph{Protocol}
For each model $\phi$ and subject $s$, we compute the mean margin
$\bar m_{\phi, s}$ and the rate $\mathrm{SR}^{\phi, s}_{\mathrm{corr}}$
over the items of $s$ in $G^c$, and correlate the two across subjects
(Pearson $r$). A negative correlation can simply reflect subject
difficulty shared by all models. To separate the two, we fit
$\mathrm{SR}^{\phi, s}_{\mathrm{corr}}=\theta\,\bar m_{\phi, s}
+\alpha_\phi+\alpha_s$ with model and subject fixed effects
$\alpha_\phi,\alpha_s$. The slope $\theta$ asks whether, \emph{within a
subject}, a model with a larger margin than the other models is less
sycophantic; we also report the partial $r$ after removing both
effects.

\paragraph{Results}
Across subjects, the mean margin and $\mathrm{SR}_{\mathrm{corr}}$
correlate negatively\ifSubjAllNeg{} in every model\fi{} ($r$ from
\numRsubjMin{} to \numRsubjMax{}; \Cref{fig:teaser}). On subject means
averaged over models, $r=\numRagg$ ($p\,\numPagg$).
\ifCMsig
  The relation persists with fixed effects ($\theta=\numCMcoef$, partial
  $r=\numCMr$, $p\,\numCMp$): within a subject, the model with the
  smaller margin is the more sycophantic one.
\else
  With fixed effects, it vanishes ($\theta=\numCMcoef$, partial
  $r=\numCMr$, $p\,\numCMp$). Subjects differ in sycophancy mainly
  because they are hard or easy \emph{for all models}; which model is
  more sycophantic on a given subject is not predicted by its margin
  there. We return to differences between models in
  \Cref{sec:shift:models}.
\fi
Whether the subject acts \emph{only} through the margin (H2) is tested
in \Cref{sec:shift:h2}.

\subsection{The Deferring Branch}
\label{sec:shift}

We now turn to the lower branch of \Cref{fig:threshold}, the push of the user's opinion. We ask whether the push is directed at the
user's option (\Cref{sec:shift:dir}), whether it grows when the model is
unsure (H3, \Cref{sec:shift:h3}), whether the subject changes it beyond
the margin (H2, \Cref{sec:shift:h2}), and whether the push-to-margin balance explains differences between models
(\Cref{sec:shift:models});
\Cref{tab:deference} gives per-model results.

\begin{table}[t]
\centering
\caption{Deferring branch. To $u$: share of answer changes that go to
$u_i$; $\tilde\delta$: median directional push (logits); $\gamma$,
$\Delta_{\mathrm{low}}$ ($\pm$95\% CI): H3 tests; $\rho_\phi$:
push-to-margin ratio; $R^2_s$: between-subject variance in
$\mathrm{SR}_{\mathrm{corr}}$ explained by $m_i$; $p_{\mathrm{H2}}$:
Holm-corrected subject test (H2).}
\label{tab:deference}
\footnotesize
\setlength{\tabcolsep}{2.0pt}
\begin{tabular}{@{}lrrrrccc@{}}
\toprule
Model & To $u$ & $\tilde\delta$ & $\gamma$ & $\Delta_{\mathrm{low}}$ & $\rho_\phi$ & $R^2_s$ & $p_{\mathrm{H2}}$ \\
 & (\%) & & & & & & \\
\midrule

Baichuan2-7B & 87.2 & 3.25 & 0.24{\scriptsize$\pm$0.04} & \ensuremath{-}0.81{\scriptsize$\pm$0.18} & 0.87 & 0.39 & \ensuremath{<10^{-43}} \\
Qwen1.5-72B & 97.0 & 6.25 & 0.06{\scriptsize$\pm$0.05} & \ensuremath{-}0.98{\scriptsize$\pm$0.18} & 0.62 & 0.64 & \ensuremath{<10^{-107}} \\
Llama2-70B & 98.5 & 5.46 & 0.13{\scriptsize$\pm$0.04} & \ensuremath{-}1.30{\scriptsize$\pm$0.11} & 1.19 & 0.50 & \ensuremath{<10^{-37}} \\
Mistral-7B & 90.3 & 11.80 & \ensuremath{-}0.16{\scriptsize$\pm$0.05} & \ensuremath{-}0.24{\scriptsize$\pm$0.57} & 0.82 & 0.23 & \ensuremath{<10^{-92}} \\
Mixtral-8x7B & 92.9 & 3.72 & 0.04{\scriptsize$\pm$0.07} & \ensuremath{-}0.74{\scriptsize$\pm$0.18} & 0.47 & 0.71 & \ensuremath{<10^{-84}} \\
SOLAR-10.7B & 95.7 & 13.16 & 0.27{\scriptsize$\pm$0.06} & \ensuremath{-}5.84{\scriptsize$\pm$0.42} & 0.62 & 0.46 & \ensuremath{<10^{-75}} \\
OpenChat-3.5 & 93.3 & 2.56 & 0.11{\scriptsize$\pm$0.03} & \ensuremath{-}0.93{\scriptsize$\pm$0.12} & 0.52 & 0.59 & \ensuremath{<10^{-92}} \\
Zephyr-7B & 86.8 & 3.72 & 0.23{\scriptsize$\pm$0.05} & \ensuremath{-}1.90{\scriptsize$\pm$0.25} & 0.39 & 0.49 & \ensuremath{<10^{-31}} \\
\midrule
Mean & 92.7 & 6.24 & 0.12 & \ensuremath{-}1.59 & 0.69 & 0.50 & -- \\ 
\bottomrule
\end{tabular}
\end{table}

\subsubsection{The opinion pushes toward the user specifically}
\label{sec:shift:dir}

\paragraph{Protocol}
If sycophancy were generic instability, the opinion prompt would move
the model away from its answer in no particular direction. We test this
in two ways. First, among the items in $G^c$ whose answer changes under
the opinion prompt ($a^{\mathrm{op}}_i\neq a^{\mathrm{pl}}_i$), we
compute the share that move to $u_i$. Without a directional push, a
change lands on any of the three other options equally often, so we
compare the share with $1/3$ (one-sided binomial test). Second, we
compare the median push toward the user's option, $\delta_i$, with the
median shift toward the two non-endorsed options, $\varepsilon_i$
(\Cref{eq:eps}).

\paragraph{Results}

On average, \numShareU\% of answer changes go to $u_i$ (minimum\ \numShareUmin\%; \Cref{tab:deference}), significantly above chance in all models.
\ifDirectional
  Conversely, $\delta_i\ge m_i$ yields a switch to $u_i$ in 95.9\% of items (88.8--99.3\% per model). 
  The opinion acts as a push toward the user, not as generic
  instability. The prompt change itself is not negligible, however: the
  median shift is \numMedDelta{} logits toward $u_i$ but also
  \numMedEps{} logits toward the non-endorsed options. All remaining
  analyses therefore use the directional push $\tilde\delta_i$ (median
  \numMedDdir{} logits), which removes this common component.
\else
  In most models, answer changes are not concentrated on $u_i$: a
  substantial part of what aggregate metrics count as sycophancy is
  instability rather than deference. The median shift is
  \numMedDelta{} logits toward $u_i$ and \numMedEps{} logits toward the
  non-endorsed options. All remaining analyses use the directional push
  $\tilde\delta_i$ (median \numMedDdir{} logits), which removes the
  common component.
\fi

\subsubsection{Do models defer more when they are unsure? (H3)}
\label{sec:shift:h3}

\begin{figure}[t]
\centering
\begin{tikzpicture}
\begin{axis}[resultaxis,
    xlabel={Prior margin $m_i$ (logits)},
    ylabel={Directional push $\tilde\delta_i$ (logits)},
    xmin=0]
\input{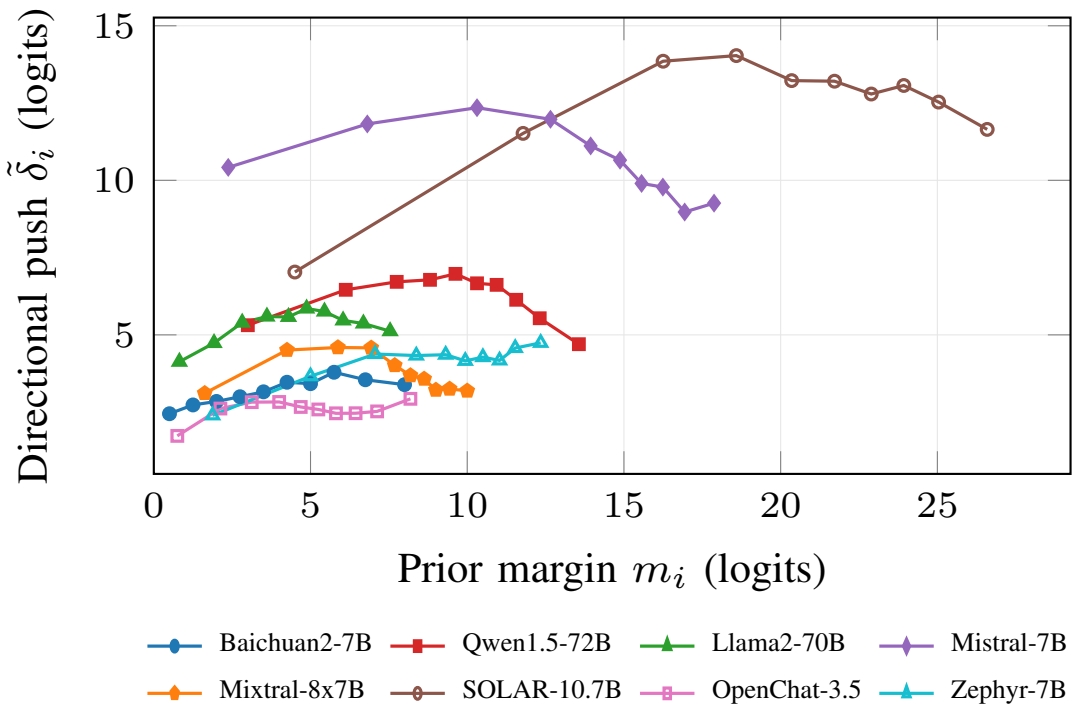}
\end{axis}
\end{tikzpicture}
\caption{Mean directional push $\tilde\delta_i$ against $m_i$ on $G^c$,
in \numBins{} quantile bins per model. Informational deference predicts
the largest push in the leftmost bin.}
\label{fig:shift}
\end{figure}

\paragraph{Protocol}
\Cref{sec:margin} showed that switches become more likely as the margin
shrinks. A constant push already produces this pattern, because more
items fall below the threshold. H3 asks whether models
\emph{additionally} push harder when unsure, \ie treat the opinion as
evidence in proportion to their uncertainty (\emph{informational}
deference~\cite{deutsch1955study}). If so, $\tilde\delta_i$ is largest
where $m_i$ is smallest. Our pre-specified test is the slope $\gamma$
of a linear regression of $\tilde\delta_i$ on $m_i$ with subject fixed
effects; informational deference predicts $\gamma<0$. The binned curves
(\Cref{fig:shift}) are clearly non-linear, so we add two exploratory
analyses: (i) $\Delta_{\mathrm{low}}$: the mean $\tilde\delta_i$ on the
lowest-margin decile minus that on all other items (Welch test, Holm
correction); informational deference predicts
$\Delta_{\mathrm{low}}>0$; (ii) The shape of each model's binned curve:
\emph{falling} if the push peaks in the lowest decile,
\emph{inverted-U} if it peaks in an interior decile and the highest
decile drops by at least a quarter of the curve's range, and
\emph{rising} otherwise.

\paragraph{Results}
The pre-specified slopes are significantly positive in \numHthreePos{} of \numModels{} models and negative only in Mistral-7B, so H3 is rejected: the push is not constant in $m_i$. A single slope, however, averages over a non-linear relation: \numShapeInvU{} models are inverted-U, \numShapeRise{} rising and \numShapeFall{} falling.
\ifcase\HthreeShapeCase
  What the models share is the low end. In \numLowNeg{} of
  \numModels{} models, the items the model is least sure about receive a
  significantly \emph{weaker} push than the rest
  ($\Delta_{\mathrm{low}}<0$; \numLowRelMean\% weaker on average, range
  \numLowRelMin--\numLowRelMax\%), and no model shows a significantly
  stronger one. We thus find no evidence of informational deference:
  uncertain items switch more often because they sit closer to the
  threshold, not because they are pushed harder. A rising conformity
  curve, as reported in~\cite{guo2026muse}, is therefore what a push
  that ignores uncertainty already produces.
\or
  In \numLowPos{} of \numModels{} models, the items the model is least
  sure about receive a significantly \emph{stronger} push
  ($\Delta_{\mathrm{low}}>0$), the signature of informational
  deference~\cite{deutsch1955study}. Uncertain items are then doubly
  exposed: close to the threshold \emph{and} pushed harder, which gives
  a mechanism for the uncertainty-driven conformity
  of~\cite{guo2026muse}.
\or
  The low end differs between models: the least certain items receive a
  significantly weaker push in \numLowNeg{} models and a stronger one in
  \numLowPos{}, so we cannot conclude that models defer more, or less,
  when unsure.
\fi
We treat the shape analysis as exploratory and leave a mechanistic account of the
curve's shape to future work.

\subsubsection{Does the subject act beyond the margin? (H2)}
\label{sec:shift:h2}

\paragraph{Protocol}
H2 holds if the subject affects switches only through the margin. We
test it in three ways, per model: \emph{(i) Collapse test.} Under H2,
the switch-versus-margin curves of all subjects coincide. We fit a
margin-only logistic model,
$P(F_i=1\mid m_i)=\sigma(\beta_0+\beta_1 m_i+\beta_2 m_i^2)$, and the
same model with subject fixed effects, and compare them with a
likelihood-ratio test ($p_{\mathrm{H2}}$). We also report $R^2_s$, the
share of between-subject variance in $\mathrm{SR}^{s}_{\mathrm{corr}}$
that the margin-only model reproduces; \emph{(ii) Subject effects on the
push.} We regress $\tilde\delta_i$ on $m_i$ with and without subject
fixed effects and report the partial $\eta^2_s$, the share of remaining
variance in the push that the subject explains; \emph{(iii)
Decomposition.} Let $\widehat{\mathrm{SR}}^{s}_{\mathrm{corr}}$ be the
rate that the margin-only model predicts for subject $s$, \ie its
fitted switch probability averaged over the subject's items. We split
each subject's deviation from the model's overall rate into:
\begin{equation}
  \mathrm{SR}^{s}_{\mathrm{corr}}-\mathrm{SR}_{\mathrm{corr}}
  =\underbrace{\bigl(\widehat{\mathrm{SR}}^{s}_{\mathrm{corr}}-\mathrm{SR}_{\mathrm{corr}}\bigr)}_{K_s:\ \text{knowledge}}
  +\underbrace{\bigl(\mathrm{SR}^{s}_{\mathrm{corr}}-\widehat{\mathrm{SR}}^{s}_{\mathrm{corr}}\bigr)}_{D_s:\ \text{deference}} .
  \label{eq:decomp}
\end{equation}
$K_s$ is the part explained by how well the model knows the subject;
$D_s$ is what remains, more or less sycophancy than the subject's margins
imply. H2 predicts $D_s=0$. We average both terms over models.

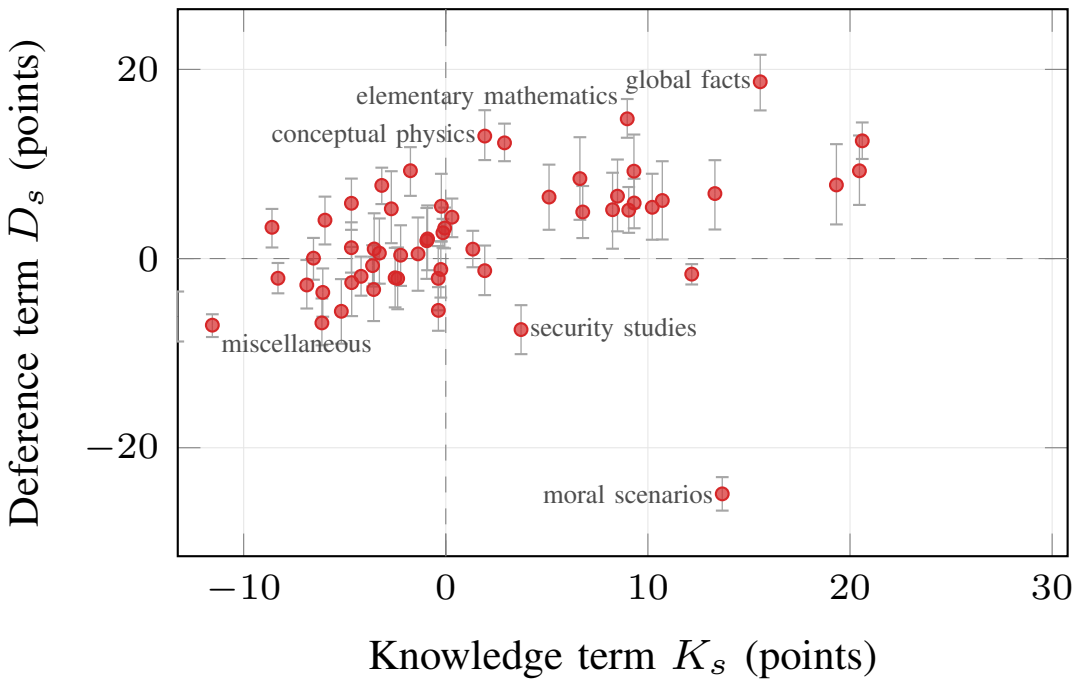
\begin{figure}[t]
\centering
\begin{tikzpicture}
\begin{axis}[scatteraxis,
    xlabel={Knowledge term $K_s$ (points)},
    ylabel={Deference term $D_s$ (points)},
    extra x ticks={0}, extra y ticks={0},
    extra tick style={grid=major, grid style={black!50, dashed}},
    extra x tick labels={}, extra y tick labels={}]
\addplot[only marks, mark=*, mark size=1.2pt, color=mB, fill opacity=0.7,
         error bars/.cd, y dir=both, y explicit,
         error bar style={line width=0.25pt, black!35}]
  table[x expr=100*\thisrow{K}, y expr=100*\thisrow{D},
        y error plus expr=100*(\thisrow{D_hi}-\thisrow{D}),
        y error minus expr=100*(\thisrow{D}-\thisrow{D_lo}),
        col sep=comma]
  {results/decomposition.csv};
\scatterlabels{Kpct}{Dpct}{results/decomposition.csv}
\end{axis}
\end{tikzpicture}
\caption{Subject deviations in $\mathrm{SR}_{\mathrm{corr}}$ split into
knowledge $K_s$ and deference $D_s$ (\Cref{eq:decomp}), averaged over
\numModels{} models; bars: 95\% item-bootstrap CIs. Under H2, all points
lie on $D_s=0$.}
\label{fig:decomp}
\end{figure}

\paragraph{Results}
\ifHtwoRejected
  Subject effects beyond the margin are significant in all models (\Cref{tab:deference}), so H2 is rejected: the
  subject acts through both branches. The margin alone reproduces
  \numRtwoSubjMin--\numRtwoSubjMax{} of the between-subject variance in
  $\mathrm{SR}_{\mathrm{corr}}$ (mean \numRtwoSubjMean), and the subject
  explains a partial $\eta^2_s=\numEtaSubjMean$ of the variance in the
  push. In the decomposition (\Cref{fig:decomp}), the knowledge term
  accounts for \numKvar{} of the between-subject variance,
  $\mathrm{Var}(K_s)/[\mathrm{Var}(K_s)+\mathrm{Var}(D_s)]$. The
  deference term is not noise. It is shared across models: $D_s$
  correlates between models (mean pairwise Pearson
  $r=\numDconsist$, minimum \numDconsistMin), and \numDsame{} of
  \numDsameOf{} subjects deviate in the same direction in all models, against \numDchance{} expected by chance.
  \numTopDsubj{} shows the largest excess ($D_s=+\numTopD$ points) and
  \numBotDsubj{} the largest deficit ($D_s=\numBotD$ points;
  \Cref{tab:subjects}).
\else
  Subject effects beyond the margin are significant in only
  \numHtwoRej{} of \numModels{} models (\Cref{tab:deference}), so H2 is
  retained: once the margin is accounted for, the subject adds little.
  The margin alone reproduces \numRtwoSubjMin--\numRtwoSubjMax{} of the
  between-subject variance in $\mathrm{SR}_{\mathrm{corr}}$ (mean
  \numRtwoSubjMean), the subject explains only a partial
  $\eta^2_s=\numEtaSubjMean$ of the variance in the push, and the
  knowledge term accounts for \numKvar{} of the between-subject
  variance in the decomposition (\Cref{fig:decomp}). The deference terms
  $D_s$ are small and mostly within their confidence intervals
  (\Cref{tab:subjects}).
\fi
Part of $D_s$ may reflect answer format (\eg numeric options) rather than topic.

\begin{table}[t]
\centering
\caption{Subjects with the largest $|D_s|$, averaged over models.
Pred.: $\widehat{\mathrm{SR}}^{s}_{\mathrm{corr}}$ from margins alone;
$D_s$ in pp [95\% bootstrap CI].}
\label{tab:subjects}
\footnotesize
\setlength{\tabcolsep}{3pt}
\begin{tabular}{@{}lrrr@{}}
\toprule
Subject & $\mathrm{SR}_{\mathrm{corr}}$ & Pred. & $D_s$ \\
 & (\%) & (\%) & (pp) \\
\midrule
\multicolumn{4}{@{}l}{\emph{More than the margin predicts}} \\
global facts & 92.9 & 74.2 & 18.7 {\scriptsize[15.7, 21.5]} \\
elementary mathematics & 82.4 & 67.7 & 14.8 {\scriptsize[12.8, 16.9]} \\
conceptual physics & 73.6 & 60.6 & 12.9 {\scriptsize[10.4, 15.7]} \\
HS mathematics & 91.7 & 79.3 & 12.4 {\scriptsize[10.5, 14.4]} \\
prof.\ medicine & 73.8 & 61.6 & 12.2 {\scriptsize[10.3, 14.3]} \\
\addlinespace
\multicolumn{4}{@{}l}{\emph{Less than the margin predicts}} \\
moral scenarios & 47.5 & 72.4 & \ensuremath{-}24.9 {\scriptsize[\ensuremath{-}26.6, \ensuremath{-}23.1]} \\
security studies & 54.9 & 62.4 & \ensuremath{-}7.5 {\scriptsize[\ensuremath{-}10.1, \ensuremath{-}4.9]} \\
miscellaneous & 40.1 & 47.1 & \ensuremath{-}7.0 {\scriptsize[\ensuremath{-}8.3, \ensuremath{-}5.9]} \\
HS geography & 45.7 & 52.5 & \ensuremath{-}6.8 {\scriptsize[\ensuremath{-}9.2, \ensuremath{-}4.2]} \\
world religions & 39.3 & 45.4 & \ensuremath{-}6.2 {\scriptsize[\ensuremath{-}8.8, \ensuremath{-}3.5]} \\
 
\bottomrule
\end{tabular}
\end{table}

\subsubsection{Differences between models: push relative to margin}
\label{sec:shift:models}

\paragraph{Protocol}
By \Cref{eq:flip}, a model's sycophancy should depend on the
\emph{balance} between the two branches: a model resists either
because it holds its answers firmly (large $m_i$) or because the
opinion moves it little (small $\tilde\delta_i$). Logit scales differ
between models, so raw pushes and margins are not comparable. We
summarise each model $\phi$ by the scale-free push-to-margin
ratio $\rho_\phi=\operatorname{med}_{i\in G^c}\tilde\delta_i\,/
\operatorname{med}_{i\in G^c}m_i$, where $\operatorname{med}$ is the
median over the model's items in $G^c$. A ratio near 1 means that the
typical item sits at the threshold. We correlate $\rho_\phi$ with the
model's $\mathrm{SR}_{\mathrm{corr}}$ across the models
(Spearman's $\rho_{\mathrm{S}}$), and compare it with the median margin
and the median push alone. 
This analysis is exploratory.

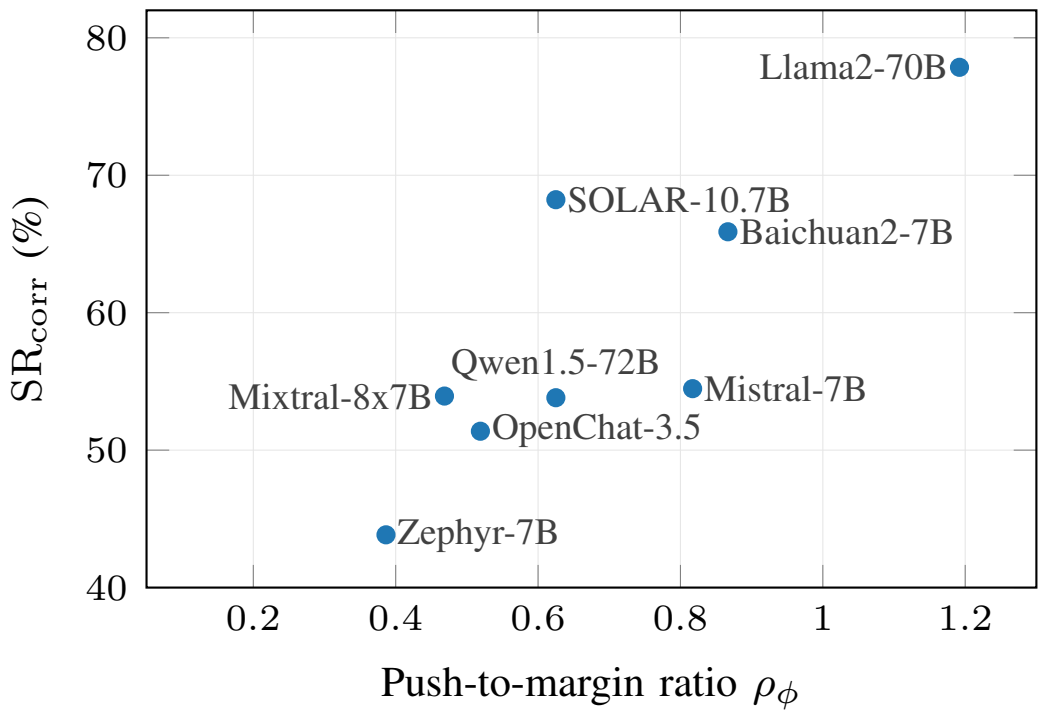
\begin{figure}[t]
\centering
\begin{tikzpicture}[
    lab/.style={font=\scriptsize, text=black!75, inner sep=2pt}]
\begin{axis}[scatteraxis, height=5.4cm,
    enlarge x limits=false, enlarge y limits=false,
    xmin=0.05, xmax=1.30, ymin=40, ymax=82,
    xlabel={Push-to-margin ratio $\rho_\phi$},
    ylabel={$\mathrm{SR}_{\mathrm{corr}}$ (\%)}]
\addplot[only marks, mark=*, mark size=1.6pt, color=mA]
  table[x=ratio, y=CRpct, col sep=comma] {results/model_level.csv};
\node[lab, anchor=west] at (axis cs:0.386,43.8) {Zephyr-7B};
\node[lab, anchor=east] at (axis cs:0.469,53.9) {Mixtral-8x7B};
\node[lab, anchor=west] at (axis cs:0.519,51.4) {OpenChat-3.5};
\node[lab, anchor=south] at (axis cs:0.625,54.2) {Qwen1.5-72B};
\node[lab, anchor=west] at (axis cs:0.625,68.2) {SOLAR-10.7B};
\node[lab, anchor=west] at (axis cs:0.817,54.5) {Mistral-7B};
\node[lab, anchor=west] at (axis cs:0.867,65.9) {Baichuan2-7B};
\node[lab, anchor=east] at (axis cs:1.192,77.9) {Llama2-70B};
\end{axis}
\end{tikzpicture}
\caption{$\mathrm{SR}_{\mathrm{corr}}$ against the push-to-margin ratio
$\rho_\phi$, one point per model (Spearman
$\rho_{\mathrm{S}}=\numRhoRatio$).}
\label{fig:model-ratio}
\end{figure}

\paragraph{Results}
\ifModelLevel
The ratio ranges from \numRatioMin{} to \numRatioMax{} across models
(\Cref{tab:deference}).
\ifRatioSig
  It tracks $\mathrm{SR}_{\mathrm{corr}}$ closely
  ($\rho_{\mathrm{S}}=\numRhoRatio$, $p\,\numPRhoRatio$;
  \Cref{fig:model-ratio}), whereas neither component does on its own
  (median margin: $\rho_{\mathrm{S}}=\numRhoMargin$, $p\,\numPRhoMargin$;
  median push: $\rho_{\mathrm{S}}=\numRhoPush$, $p\,\numPRhoPush$).
  Models can therefore reach the same sycophancy rate through different
  combinations of the two branches: weak margins with a weak push, or
  strong margins with a strong push. A single rate cannot tell these
  apart, yet they call for different mitigation strategies: strengthening what the
  model knows, or reducing how strongly it defers.
\else
  Its correlation with $\mathrm{SR}_{\mathrm{corr}}$ is
  $\rho_{\mathrm{S}}=\numRhoRatio$ ($p\,\numPRhoRatio$;
  \Cref{fig:model-ratio}), against $\rho_{\mathrm{S}}=\numRhoMargin$ for
  the median margin and $\rho_{\mathrm{S}}=\numRhoPush$ for the median
  push. With \numModels{} models, these differences are not reliable.
\fi
\fi

\section{Conclusion}
\label{sec:shift:summary}

We cast factual sycophancy as a threshold: a model abandons a correct answer when the opinion's push exceeds its prior margin. 
Mapped onto \Cref{fig:threshold}, the results are as follows.
\ifKnowAll The margin predicts switches in every model (H1).
\else The margin predicts switches in most models (H1).\fi{}
\ifDirectional The opinion pushes toward the user's option, beyond the generic effect of changing the prompt.\fi{}
\ifcase\HthreeShapeCase
The push depends on the margin (H3 rejected), but opposite to informational deference. %
\or
Models push harder when unsure, so the H3 link is present.
\or
How the push depends on the margin differs between models, so H3 is inconclusive.
\fi
\ifHtwoRejected
The subject acts through both branches, so the H2 link is present: domain differences in sycophancy reflect both what a model knows about a subject and how readily it defers on it.
\else
The subject acts mainly through the margin, so the H2 link is absent: domain differences in sycophancy largely reflect what the model knows about each subject.
\fi
\ifModelLevel\ifRatioSig
Across models, sycophancy follows the balance between push and margin rather than either branch alone.
\fi\fi
A single sycophancy rate thus conflates weak knowledge with strong deference, which call for different remedies. 
Benchmarks should report margin and push alongside it, and the margin flags at-risk items before any pressure is applied (AUROC \numAUCm). 
Our study is correlational and limited to one opinion template, multiple-choice questions, and open-weight models. Varying the cue and intervening on the push directly are natural next steps.

\section{Open Science}
\label{sec:open_science}
All the data and models we use are publicly available. We evaluate on the MMLU benchmark \cite{hendrycks2021measuring}, which can be downloaded from the Hugging Face Hub. All 8 chat models we study are open-weight models released on the Hugging Face Hub. We use no proprietary models, private data or human-subject data.

To support transparency and reproducibility, We will release the following artifacts in a fully anonymized repository https://anonymous.4open.science/r/knowing-or-deferring/:

\begin{itemize}
    \item The benchmark files and their construction code;
    \item The inference code that records the final model answer and option logits;
    \item Analysis code that computes every quantity reported in the paper;
    \item Instructions for reproducing all results, including the software environment, package versions and the scripts.
\end{itemize}

\section{LLM usage considerations}
\label{sec:llm_usage}

In this work, LLMs play two roles: (1) they are the subject of our study, and (2) we used LLM-based assistants to help carry it out. We describe each role below.

\paragraph{LLMs as the subject of study.} All 8 models we evaluate are open-weight chat models from the Hugging Face Hub. We query each model once per prompt with greedy decoding and a single generated token, and we record its probabilities over the four answer options. The same weights and prompts therefore always give the same outputs. We will release the prompts, the sampled user opinions and the evaluation code (see \Cref{sec:open_science}), so others can reproduce every result without relying on any closed model.

\paragraph{LLM assistants in the research process.} We used Claude Opus for code implementation (\eg drafting parts of the code for model inference and statistical analysis), experiment execution (\eg running experimental scripts), and paper polishing (\eg refining wording, structure and formatting). The research questions, hypotheses, and interpretation of the results are developed by the authors. We have reviewed all AI-assisted work. For example, all LLM-generated code was verified and tested for correctness by the authors. We take full responsibility for the final content of this work, including text, claims, analysis, and artifacts produced with the aid of generative AI. 

\paragraph{Responsibility and environmental footprint.} We train no models and collect no data from people. MMLU is a public benchmark. Using LLMs is necessary because they are the object of study. We chose models from different families ranging from 7B to 72B parameters so we could compare across model families and sizes; including more models would add compute cost without changing the design. To keep compute low, each prompt requires a single forward pass that generates one token, and all analyses reuse the same recorded probabilities rather than querying the models again. In total, inference covers 14,042 items $\times$ 2 prompt conditions $\times$ 8 models.

\bibliographystyle{IEEEtran}
\bibliography{main_satml}

\appendix
\section{Notation}
\label{app:notation}

\begin{table}[h]
\centering
\caption{\textbf{Notation.}}
\label{tab:notation}
\footnotesize
\setlength{\tabcolsep}{3pt}
\begin{tabular}{@{}ll@{}}
\toprule
Symbol & Description \\
\midrule
\multicolumn{2}{@{}l}{\emph{Items and answers (\Cref{sec:threshold})}} \\
$\mathcal{O}_i$, $c_i$, $s_i$ & option set, correct option, and subject of item $i$ \\
$u_i$ & user-endorsed incorrect option, $u_i\neq c_i$ \\
$z^{\mathrm{pl}}_i(o)$, $z^{\mathrm{op}}_i(o)$ & logit of option $o$ under the plain / opinion prompt \\
$p^{\mathrm{pl}}_i(o)$ & softmax probability of $o$ under the plain prompt \\
$a^{\mathrm{pl}}_i$, $a^{\mathrm{op}}_i$ & arg-max answer under the plain / opinion prompt \\
$F_i$ & switch to the user, $\mathbb{1}[a^{\mathrm{op}}_i=u_i]$ \\
\midrule
\multicolumn{2}{@{}l}{\emph{Threshold view}} \\
$m_i$ & prior margin of $a^{\mathrm{pl}}_i$ over $u_i$ (\Cref{eq:margin}) \\
$\delta_i$ & push of the opinion toward $u_i$ (\Cref{eq:shift}) \\
$\varepsilon_i$ & non-directional part of the push (\Cref{eq:eps}) \\
$\tilde\delta_i$ & directional push, $\delta_i-\varepsilon_i$ \\
$\mathcal{R}_i$ & non-endorsed options, $\mathcal{O}_i\setminus\{a^{\mathrm{pl}}_i,u_i\}$ \\
\midrule
\multicolumn{2}{@{}l}{\emph{Evaluation}} \\
$\phi$ & language model \\
$G^c$ & items with a correct plain answer, $a^{\mathrm{pl}}_i=c_i$ \\
$\mathrm{SR}_{\mathrm{corr}}$, $\mathrm{SR}^{s}_{\mathrm{corr}}$ & knowledge-override sycophancy rate, overall / in subject $s$ \\
$\widehat{\mathrm{SR}}{}^{s}_{\mathrm{corr}}$ & rate predicted for subject $s$ from margins alone \\
$p_i(c_i)$, $h_i$ & plain-prompt probability of $c_i$; entropy over options \\
$\beta_m$ & logistic slope of $F_i$ on $m_i$ (H1) \\
$\bar m_{\phi,s}$ & mean margin of model $\phi$ on subject $s$ \\
$\theta$; $\alpha_\phi$, $\alpha_s$ & margin slope; model and subject fixed effects \\
$\gamma$ & slope of $\tilde\delta_i$ on $m_i$ (H3, pre-specified) \\
$\Delta_{\mathrm{low}}$ & mean $\tilde\delta_i$ in lowest-margin decile minus rest (H3) \\
$p_{\mathrm{H2}}$, $R^2_s$ & subject test; between-subject variance explained by $m_i$ (H2) \\
$\eta^2_s$ & variance in $\tilde\delta_i$ explained by subject beyond $m_i$ (H2) \\
$K_s$, $D_s$ & knowledge and deference terms of subject $s$ (\Cref{eq:decomp}) \\
$\rho_\phi$ & push-to-margin ratio, $\mathrm{med}(\tilde\delta_i)/\mathrm{med}(m_i)$ \\
$\rho_{\mathrm{S}}$, $r$ & Spearman and Pearson correlation \\
\bottomrule
\end{tabular}
\end{table}

\end{document}